%% file: main.tex
\documentclass[10pt,twocolumn,letterpaper]{article}

\usepackage[pagenumbers]{cvpr}

\input{preamble}

\definecolor{cvprblue}{rgb}{0.21,0.49,0.74}
\usepackage[breaklinks,colorlinks,allcolors=cvprblue]{hyperref}

\def\confName{CVPR}
\def\confYear{2027}

\title{CAFT: Unified Tactile Encoding with Contact-Anchored Force over Time}

\author{
  Yan Yang$^{1,*}$ \quad Tongyu Wei$^{1,*}$ \quad Siyuan Zhang$^{1}$ \\
  Xuetao Xing$^{1,\dagger}$ \quad Huaxia Xia$^{1}$ \\
  $^{1}$Linkerbot (Beijing) Technology Co., Ltd., China \\
  $^{*}$Equal contribution. \quad $^{\dagger}$Corresponding author:
  \href{mailto:xuetao@linkerbot.cn}{\texttt{xuetao@linkerbot.cn}}.
}

\begin{document}
\makeatletter
\AddToShipoutPicture*{%
  \AtTextUpperLeft{%
    \put(\LenToUnit{0pt},\LenToUnit{24pt}){%
      \includegraphics[height=22pt]{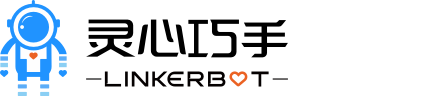}%
    }%
  }%
}
\makeatother
\maketitle
\input{sec/0_abstract}    
\input{sec/1_intro}

\input{sec/2_related_work}
\input{sec/3_method}
\input{sec/4_experiments}
\input{sec/5_conclusion}

\FloatBarrier
\input{sec/6_llm_statement}
{
    \small
    \bibliographystyle{ieeenat_fullname}
    \bibliography{main}
}

\clearpage
\onecolumn
\input{sec/X_suppl}

\end{document}

%% file: preamble.tex
\usepackage{colortbl}
\usepackage{placeins}
\usepackage{indentfirst}

\makeatletter
\renewcommand{\paragraph}[1]{%
  \par
  \noindent\textbf{#1}\par
}
\makeatother



%% file: sec/0_abstract.tex
\begin{abstract}
Tactile signals provide essential information for precise robotic manipulation. However, differences in sensing modalities and measurable force components make it challenging to construct reusable tactile representations.
We propose CAFT (Contact-Anchored Force over Time), a unified tactile representation and encoding framework that learns from heterogeneous sensor data through a shared encoder.
CAFT provides a common input interface for calibrated three-axis force estimates from visuotactile sensors and scalar normal-force measurements from piezoresistive arrays.
By jointly encoding tactile values and their three-dimensional sensing-site positions over the observed history, CAFT produces tactile tokens that capture the spatial distribution and temporal evolution of contact forces for downstream policy learning.
We integrate CAFT into ACT-based and FTP-1 policies and evaluate its effectiveness on the UniVTAC simulation benchmark.
On the evaluated simulation task suite, a CAFT-equipped FTP-1 policy achieves an average success rate of 95.33\%, exceeding the FTP-1 baseline of 66.67\% by 28.67 percentage points.
Across three real-world O6 tasks, CAFT + FTP-1 improves the aggregate success rate over FTP-1 from 38.33\% to 53.33\%.
Representation probing further indicates that joint training on calibrated force observations from different tactile sensors yields more informative tactile features.

These results demonstrate the effectiveness of CAFT for manipulation and support shared tactile encoding as a reusable interface between heterogeneous sensing technologies and robot policies.\par\noindent
Project page: \href{https://linkerbot-org.github.io/CAFT/}{linkerbot-org.github.io/CAFT}.
\end{abstract}


%% file: sec/1_intro.tex
\section{Introduction}
\label{sec:intro}

\begin{figure*}[!t]
    \centering
    \includegraphics[width=\textwidth]{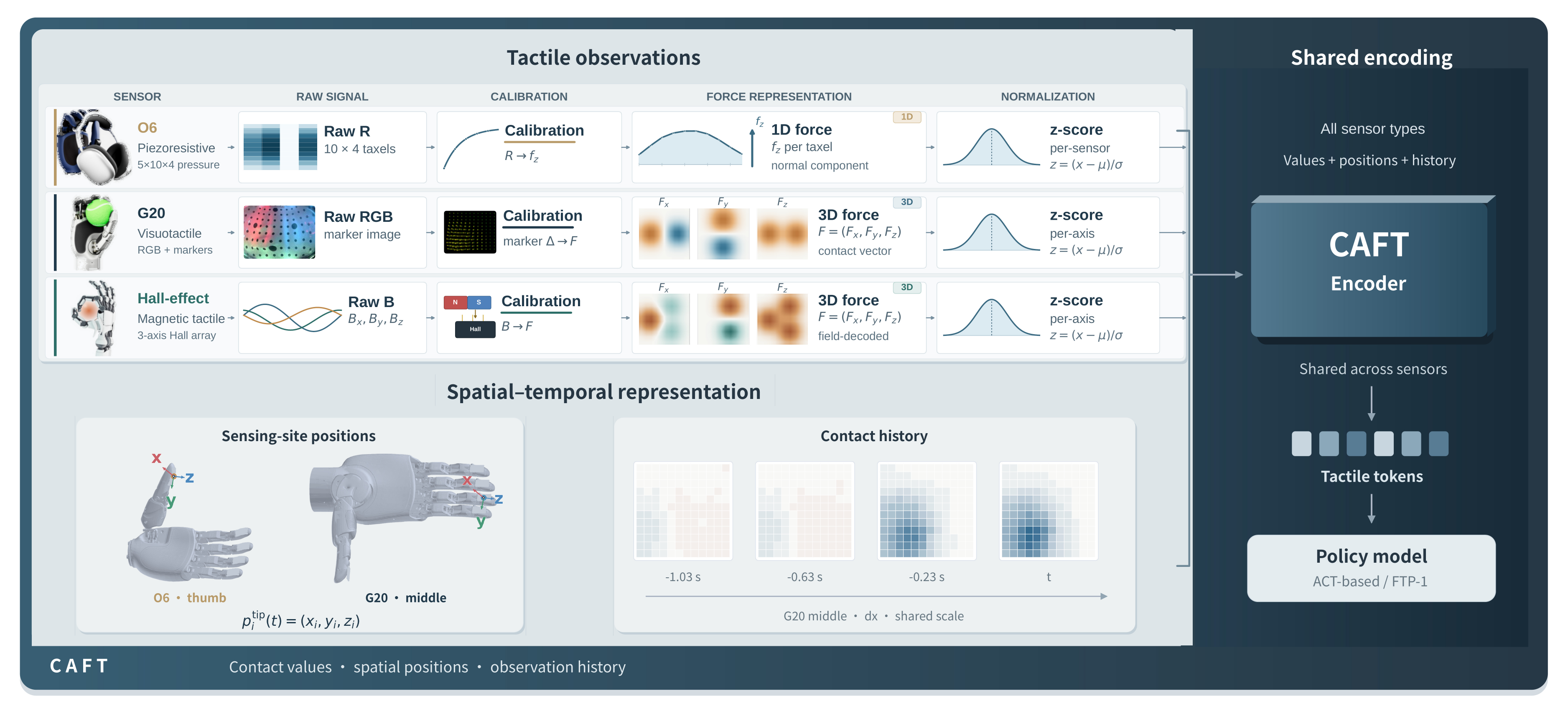}
    \caption{\textbf{Overview of CAFT.} Top: sensor-specific raw signals are mapped through calibration into a common contact-force representation; representative O6 and G20 examples are shown. Bottom: fingertip-local sensing-site positions and a measured contact history. Right: a shared encoder produces tactile tokens for downstream manipulation policies. Raw signals are shown only to illustrate the calibration stage; the shared encoder receives calibrated force measurements. The Hall-effect row and normalization inset are conceptual illustrations: Hall-effect sensing is not experimentally evaluated, and all experiments use the shared physical normalization in Sec.~\ref{sec:method_encoder}. Hand poses and sensing-site geometry are illustrative.}
    \label{fig:caft_overview}
\end{figure*}

Precise robotic manipulation depends on local interaction states, such as whether an object has been grasped, is beginning to slip, or an insertion is aligned. Vision and proprioception provide essential scene and robot-state information, but may not fully reveal these states when contact regions are occluded or force changes are small. Tactile sensing supplies complementary measurements of contact and force at the sensor surface, supporting more informed control in contact-rich tasks~\cite{calandra2018more,yuan2017gelsight}. However, tactile observations are highly heterogeneous across sensor families. Hall-effect sensors, piezoresistive arrays, and visuotactile sensors differ in transduction mechanism, signal modality, dimensionality, spatial sampling, units, measurement frame, calibration, and temporal resolution~\cite{yuan2017gelsight,sundaram2019stag,park2023magtac}. Raw observations are therefore difficult to share across platforms. This motivates representations that abstract away hardware-specific formats while preserving physically meaningful contact evidence, including force components, their spatial anchoring, and temporal history.

Existing approaches largely preserve sensor-specific processing before sharing information. T3~\cite{zhao2024transferable} and FTP-1~\cite{yuan2026ftp1} assign dedicated encoders to different tactile formats before projecting them into a shared latent or token space. This preserves modality-specific processing while enabling information sharing. Recent studies further reduce cross-sensor shift through sensor-invariant features, signal translation, modality-specific encoders with shared latent spaces, and force-grounded representations~\cite{gupta2025sit,grella2025touch,bi2026htt,park2026tactx,chen2026uniforce,han2026lingbot}. These methods still generally rely on sensor-specific input processing, paired cross-sensor observations, or force as a learned latent variable. When the sensor model, spatial layout, force range, or mounting changes, physical correspondences must therefore be relearned or explicitly reconciled.


We instead unify force-sensitive tactile sensors at the input level. Each measurement contains the observable force components, a three-dimensional sensing-site position, and an availability mask that distinguishes unmeasured components from measured zeros. Forces are expressed in a contact-local frame with the z-axis along the contact normal and the y-axis along the fingertip direction, while positions use the local frame of the corresponding fingertip. Sensor-specific calibration maps observations to this common interface, while the availability mask preserves each sensor's observable force subset. At downstream inference, calibration handles sensor-specific input mapping, and a shared-weight encoder processes calibrated force measurements. Pretraining additionally uses sensor-specific reconstruction decoders, which are discarded before policy training.

Because contact signals are spatially localized and temporally evolving, calibrated forces provide both a physically interpretable measure of loading and a common basis across sensing technologies~\cite{do2022densetact2,chen2026genforce}. Building on this representation, we introduce CAFT, a shared tactile encoder that jointly encodes force values, three-dimensional anchors, and availability masks using Fourier positional features and geometry-aware spatial encoding, models the observation history, and outputs tactile tokens for downstream policies. Figure~\ref{fig:caft_overview} illustrates this organization.

We integrate CAFT into ACT-based and FTP-1 policies on the UniVTAC benchmark. CAFT improves average success in both policy families; CAFT + FTP-1 achieves 95.33\%, compared with 66.67\% for FTP-1. Linear probing also shows that heterogeneous pretraining improves task-phase decodability over single-sensor pretraining.

Our contributions are threefold:
\begin{itemize}
\item \textbf{Unified force-centric tactile interface.} CAFT represents calibrated forces, 3D contact anchors, observation histories, and availability masks as shared tokens. Sensor-specific calibration maps each supported sensor to this interface, allowing a shared encoder to process measurements while preserving which force components each sensor observes.

\item \textbf{Heterogeneous tactile pretraining.} We jointly pretrain the shared encoder on calibrated data from different tactile sensors and evaluate the resulting representations against single-sensor pretraining using task-phase linear probes.

\item \textbf{Integration across policy backbones.} We integrate CAFT into FTP-1 and ACT-based policies and evaluate both integrations on the UniVTAC benchmark, demonstrating improved mean success across the evaluated task suite.
\end{itemize}

We will release the pretrained CAFT encoder weights to support further research and reuse.

%% file: sec/2_related_work.tex
\section{Related Work}
  \label{sec:related_work}

  \subsection{Force Estimation and Tactile Calibration}
  \label{sec:tactile_sensing}

  Tactile sensors expose local contact conditions through different transduction
  mechanisms, including vision-based deformation and resistive and magnetic responses~\cite{yuan2017gelsight,sundaram2019stag,park2023magtac}. For manipulation tasks
  that require regulating grip or insertion forces, a central sensing objective is
  to relate these heterogeneous observations to the mechanical loads acting at
  contact. Calibrated force estimates provide an explicit description of load
  magnitude and, where measurable, direction, while spatially distributed estimates
  further describe how loads are distributed over the sensing surface. Force is
  therefore a useful intermediate representation for control and a potential common
  description across sensing technologies. It is not, however, a lossless summary
  of tactile observations: contact geometry and temporal evolution may carry
  additional task-relevant information.

  Prior work has pursued this connection through tactile force estimation.
  DenseTact 2.0~\cite{do2022densetact2} and 9DTact~\cite{lin20239dtact} recover
  contact geometry and estimate force from tactile images,
  demonstrating that optical observations can support physically interpretable
  measurements. GenForce~\cite{chen2026genforce} further investigates transferable
  force estimation across tactile sensors and demonstrates its use in grasping and
  slip compensation. These studies establish the feasibility and practical
  relevance of recovering force information from heterogeneous observations.

  Calibration is essential to this process and remains sensor- and
  geometry-dependent. TensorTouch~\cite{do2026tensortouch} combines finite-element
  analysis and learning to recover dense deformation and stress fields from tactile
  images, whereas curvature-aware calibration~\cite{zhong2026curvature} shows that
  force accuracy degrades when flexible sensors are mounted on non-planar surfaces
  unless the mounting geometry is taken into account. These studies emphasize that
  reliable force estimates depend on sensor and mounting characteristics. How
  calibrated force measurements can define a common input for shared representation
  learning remains an open question.

  \subsection{Shared and Transferable Tactile Representations}
  \label{sec:tactile_representation}

  Tactile representation learning aims to extract features that support perception
  and control across tasks and sensing configurations. Sparsh investigates
  self-supervised pretraining on tactile images to obtain representations that
  generalize across tasks and sensors~\cite{higuera2024sparsh}.

  Prior work on heterogeneous sensors can be viewed through three complementary
  strategies. First, input-level approaches attempt to remove or translate
  sensor-specific variation. SITR learns sensor-invariant representations for
  optical tactile sensors from simulated sensor designs and minimal real-world
  calibration~\cite{gupta2025sit}, while touch-to-touch translation learns a direct
  mapping between paired tactile sensing technologies~\cite{grella2025touch}.
  Second, T3, FTP-1, HTT, and TactX retain sensor-specific or modality-specific
  encoders and align their latent features or tokens through shared trunks, paired
  contacts, or both~\cite{zhao2024transferable,yuan2026ftp1,bi2026htt,park2026tactx}.
  Third, GenForce and UniForce ground cross-sensor learning in force. In particular,
  UniForce canonicalizes heterogeneous signals and learns a shared latent force
  space through inverse and forward dynamics~\cite{chen2026genforce,chen2026uniforce}.
  In addition, concurrent work LingBot-Touch learns a unified representation across
  piezoresistive, magnetic, and visuotactile sensors and integrates tactile tokens
  into multiple policy backbones~\cite{han2026lingbot}.

  Prior methods rely on input translation, sensor-specific encoding, or a learned
  force latent. CAFT instead uses calibrated per-site forces as the shared input,
  avoiding sensor-specific input encoders in the shared downstream representation
  while retaining sensor-specific calibration.

  \subsection{Spatial Encoding and Policy Integration}
  \label{sec:spatial_policy_integration}

  Fourier positional features can represent continuous three-dimensional sensing
  locations~\cite{tancik2020fourier}, while Tactile-JEPA shows that preserving the
  topology of sparse distributed sensing elements can improve self-supervised tactile
  representations~\cite{kovtun2026tactilejepa}. These methods address spatial
  encoding, while CAFT additionally maps supported sensors to a common calibrated
  force interface.

  Tactile information has also been incorporated into end-to-end manipulation
  policies. ACT provides a Transformer-based imitation-learning backbone for
  fine-grained manipulation~\cite{zhao2023learning}. FTP-1 unifies heterogeneous
  tactile modalities within a generalist policy, while concurrent work
  LingBot-Touch demonstrates tactile-token reuse across multiple policy
  backbones~\cite{yuan2026ftp1,han2026lingbot}. CAFT complements these approaches by
  mapping supported sensor observations to a shared calibrated-force interface
  before encoding, so the resulting tactile tokens can be used by different policy
  backbones.

%% file: sec/3_method.tex
\section{Method}
\label{sec:method}

\begin{figure*}[!t]
    \centering
    \includegraphics[width=\textwidth]{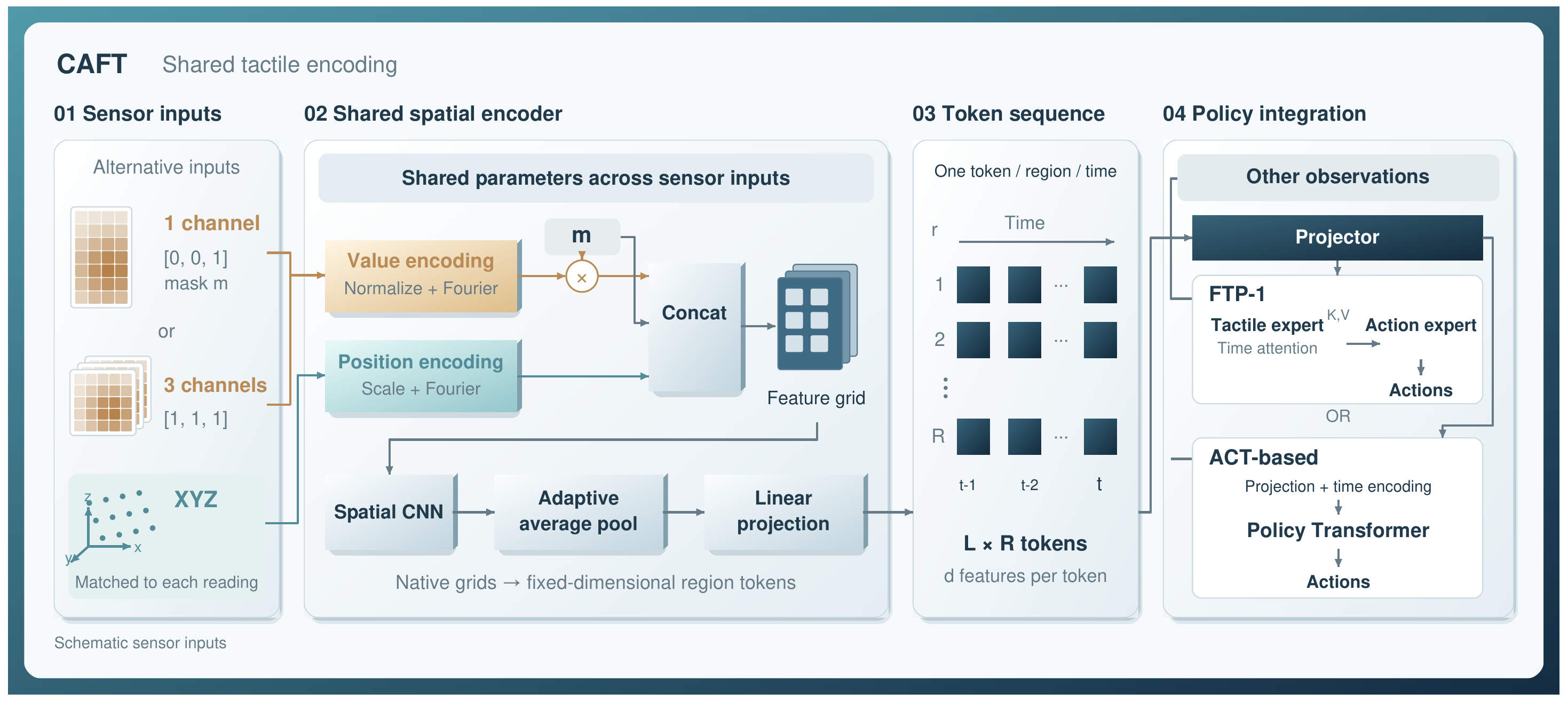}
    \caption{\textbf{CAFT architecture.} Calibrated scalar and three-component force arrays are paired with fingertip-local sensing-site positions, availability masks, and observation history. A shared spatial encoder and causal temporal Transformer produce tactile tokens that are integrated into FTP-1 or ACT-based policies. The two policy branches illustrate alternative integrations; sensor arrays are schematic.}
    \label{fig:caft_architecture}
\end{figure*}

CAFT converts every supported tactile observation into a common sequence of contact-force measurements and encodes this sequence with one shared-weight tactile encoder. Figure~\ref{fig:caft_architecture} summarizes the interface and token flow. We first define the calibrated force representation, then describe the shared spatiotemporal encoder, the tactile-token interface, and heterogeneous pretraining.

\subsection{Calibrated Contact-Force Representation}
\label{sec:method_calibration}
\label{sec:method_input}

Let $\mathbf O_{t,r}\in\mathbb R^{H_r\times W_r\times K_r}$ denote the raw observation of sensing region $r$ at time $t$, where $H_r$ and $W_r$ define its native grid and $K_r$ is the number of raw channels. Sensor-specific calibration produces a three-channel local-force array
\begin{equation}
    \widehat{\mathbf F}_{t,r}
    =
    \mathcal C_r\!\left(\mathbf O_{t,r}\right)
    \in\mathbb R^{H_r\times W_r\times3}.
    \label{eq:calibrated_force}
\end{equation}
O6 provides calibrated scalar normal force through its manufacturer per-taxel calibration. For G20, a per-fingertip ridge mapping predicts \([F_x,F_y,|F_z|]\) from the normalized \(12\times12\times3\) deformation map. In both cases, components without a validated measurement are marked unavailable rather than assigned a physical zero.

Force components use a common contact-local basis. At sensing site $i$, the $z$-axis follows the calibrated contact normal and the $y$-axis is the fingertip direction projected onto the tangent plane; the $x$-axis completes the right-handed basis. Compression is positive. Thus, a normal-only measurement is $(0,0,f_n)$, whereas a three-axis measurement retains its local components. Sensing-site positions $\mathbf p_{r,i}^{\mathrm{tip}}$ are expressed in the local frame of the corresponding fingertip. This separation preserves the semantic meaning of normal and tangential force across different sensor mountings while retaining each sensing site's position on the fingertip.
All forces are expressed in Newtons and positions in meters. Cross-sensor differences therefore reflect contact state rather than sensor-specific units or axes.

The interface contains the observable force components, the sensing-site position, and an availability mask. Let
\begin{equation}
    m_{t,r,i,c}=a_{t,r,i,c}\,v_{t,r,i},
    \label{eq:availability_mask}
\end{equation}
where $a$ indicates whether component $c$ is exposed by the current sensor configuration and $v$ indicates measurement validity. A measured zero has $m=1$, while an unmeasured or invalid component has $m=0$. For pretraining, an artificial spatial mask $M_{t,r,i}$ is applied separately, and the observed-component indicator is
\begin{equation}
    o_{t,r,i,c}=m_{t,r,i,c}\left(1-M_{t,r,i}\right).
    \label{eq:observed_component_mask}
\end{equation}
During downstream training and inference, $M=0$. The encoder receives no sensor identifier.

\subsection{Shared Spatiotemporal Tactile Encoder}
\label{sec:method_encoder}

For each sensing site \(i\), let \(F_{\mathrm{ref}}>0\) be a shared physical force scale fixed across sensor models. Force components are normalized as
\begin{equation}
    \bar f_{i,c}
    =
    \operatorname{clip}\!\left(
    \frac{f_{i,c}}{F_{\mathrm{ref}}},
    -1,
    1
    \right).
    \label{eq:force_normalization}
\end{equation}
This normalization preserves absolute force magnitude across sensors. Let \(F_{r,c}^{\mathrm{sat}}>0\) denote the known hardware full-scale force for component \(c\) of sensor \(r\). We encode saturation separately as
\begin{equation}
    s^{\mathrm{sat}}_{i,c}
    =
    \begin{cases}
    \mathbf 1\!\left[|f_{i,c}|\ge F_{r,c}^{\mathrm{sat}}\right], & c\ \text{is available},\\
    0, & \text{otherwise}.
    \end{cases}
    \label{eq:hardware_saturation_indicator}
\end{equation}
\(F_{\mathrm{ref}}\) is a fixed normalization constant selected before training from the supported force range and shared across sensor models; it is neither learned nor calibrated per sensor. In contrast, \(F_{r,c}^{\mathrm{sat}}\) is a sensor property obtained from calibration and hardware specifications. The saturation indicator is computed before clipping and is distinct from the normalization scale. The fingertip-local position is normalized by a fixed length scale \(s_p\).

Using the masks from Sec.~\ref{sec:method_input}, the site feature is
\begin{equation}
\begin{aligned}
    \mathbf e_i=\operatorname{Concat}\!\bigl(&
    o_{i,x}\phi_f(\bar f_{i,x}),\,
    o_{i,y}\phi_f(\bar f_{i,y}),\,
    o_{i,z}\phi_f(\bar f_{i,z}),\\
    &\mathbf m_i,\,
    \mathbf o_i,\,
    \mathbf o_i\odot\mathbf s^{\mathrm{sat}}_i,\,
    \phi_p(\bar{\mathbf p}_i)\bigr),
\end{aligned}
\label{eq:joint_feature}
\end{equation}
where $\phi_f$ and $\phi_p$ augment normalized force values and positions with Fourier features. Multiplying force features by $o_{i,c}$ prevents missing, invalid, or artificially masked components from being interpreted as measured zeros.

Features are arranged on each native grid and processed by a shared convolutional network. Adaptive average pooling followed by a shared projection produces a region token
\begin{equation}
    \mathbf z_{t,r}
    =
    \mathbf W\,\operatorname{AvgPool}\!\left(g_\theta(\mathbf E_{t,r})\right)
    +\mathbf b_z,
    \label{eq:region_token}
\end{equation}
where $g_\theta$ is the shared spatial encoder and $\mathbf z_{t,r}\in\mathbb R^d$.
A causal Transformer models contact history:
\begin{equation}
    [\mathbf h_{t-\Delta_1,r},\ldots,\mathbf h_{t-\Delta_L,r}]
    =
    \mathcal T_\psi(
    \mathbf z_{t-\Delta_1,r},\ldots,\mathbf z_{t-\Delta_L,r}),
    \label{eq:temporal_encoder}
\end{equation}
where $\mathcal T_\psi$ is shared across regions and sensors. Causal attention ensures that each token depends only on present and past observations.
Only the calibration mapping and pretraining reconstruction decoder are sensor-specific; all encoding weights between the force interface and tactile tokens are shared, and no sensor identifier is provided to the encoder.

\paragraph{Tactile history and token interface.}
\label{sec:method_policy}
History-aware region tokens are concatenated chronologically:
\begin{equation}
\begin{aligned}
    \mathcal Z_t&=\operatorname{Concat}_{\mathrm{seq}}\!\left(
    \mathbf Z(t-\Delta_1),\ldots,\mathbf Z(t-\Delta_L)\right),\\
    \mathbf Z(\tau)&=[\mathbf h_{\tau,1},\ldots,\mathbf h_{\tau,R}],
\end{aligned}
\label{eq:tactile_history}
\end{equation}
producing \(LR\) tokens in a fixed canonical region order. Cross-region interactions are modeled by the downstream policy. FTP-1 processes the sequence with its tactile and action experts; the ACT-based implementation projects the tokens into its policy Transformer with temporal position embeddings. Each integration starts from the same pretrained CAFT weights and performs its own policy-specific warm-up. The encoder is then frozen for the remainder of training. Thus, the initial encoder and token interface are shared, while policy-specific warm-up may produce policy-specific encoder weights. Pretraining and downstream protocols are described in Secs.~\ref{sec:method_pretraining} and~\ref{sec:experiments}.

\subsection{Heterogeneous Tactile Pretraining}
\label{sec:method_pretraining}

We pretrain CAFT on calibrated sequences from real O6 and G20 interactions using masked force reconstruction. For each historical observation, spatial cells are masked with probability $0.5$; the latest observation is fully masked. The masks $M$, $m$, and $o$ follow Sec.~\ref{sec:method_input}, and the normalized targets follow Eq.~\eqref{eq:force_normalization}. O6 provides normal force, while each G20 sample exposes either the normal component or all three components. The reconstruction loss is
\begin{equation}
\mathcal{L}_{\mathrm{pre}}
=
\frac{
    \sum_{t,r,i,c}
    M_{t,r,i}\,m_{t,r,i,c}
    \left(\hat{\bar F}_{t,r,i,c}-\bar F_{t,r,i,c}\right)^2
}{
    \sum_{t,r,i,c}
    M_{t,r,i}\,m_{t,r,i,c}
}.
\label{eq:pretraining_loss}
\end{equation}
Sensor-specific decoders reconstruct force arrays on their native grids, whereas the spatial encoder, temporal Transformer, and projection are shared. O6 and G20 windows are directly concatenated; because their counts are similar, this provides approximately balanced sensor exposure without sensor-specific reweighting. After pretraining, the decoders are discarded and the shared encoder initializes downstream policies.

%% file: sec/4_experiments.tex
\section{Experiments}
  \label{sec:experiments}

We evaluate calibration coverage, downstream policy performance, representation quality, the main CAFT components, and a small real-world O6 deployment study.

\begin{table*}[!t]
\centering
\caption{Success rates (\%) on six simulated UniVTAC tasks. Each task-policy pair is evaluated over 100 episodes with paired evaluation seeds. The first block reports reference generalist policies, while the second block reports controlled comparisons within each policy family. Generalist-policy rows are reference results and are not necessarily training-budget matched; controlled comparisons are made within each policy family. Best or tied-best results are shown in bold. Superscript \(^*\) denotes baselines retrained or adapted under the experimental protocol in this paper.}
  \label{tab:sim_success}
  \small
  \setlength{\tabcolsep}{4pt}
  \begin{tabular}{lccccccc}
  \toprule
  \textbf{Method} & \textbf{Lift Bottle} & \textbf{Pull-out Key} &
  \textbf{Lift Can} & \textbf{Put Bottle} & \textbf{Insert Hole} &
  \textbf{Insert Tube} & \textbf{Mean} \\
  \midrule
  \multicolumn{8}{l}{\textit{Reference generalist policies}} \\
  VITaL$^*$~\cite{george2024vital}
  & 72 & 47 & 8 & 32 & 25 & 34 & 36.33 \\
  $\pi_{0.5}$~\cite{black2025pi05}
  & 97 & 38 & 72 & 16 & 31 & 41 & 49.16 \\
  InternVLA-A1~\cite{cai2026internvla}
  & 58 & 66 & 90 & 37 & 93 & 95 & 73.16 \\
  $N_0$-VTLA~\cite{neoteai2026n0vtla}
  & \textbf{99} & \textbf{99} & 88 & 60 & 95 & \textbf{99} & 90.00 \\
  \midrule
  \multicolumn{8}{l}{\textit{Controlled policy-family comparisons}} \\
  UniVTAC-ACT$^*$~\cite{chen2026univtac,zhao2023learning}
  & 64 & 51 & 26 & 68 & 22 & 56 & 47.83 \\
  CAFT + UniVTAC-ACT$^*$
  & 65 & 48 & 32 & 81 & 35 & \textbf{99} & 60.00 \\
  FTP-1~\cite{yuan2026ftp1}
  & 97 & 48 & 65 & 47 & 64 & 79 & 66.67 \\
  CAFT + FTP-1
  & 98 & \textbf{99} & \textbf{97} & \textbf{84} & \textbf{97} & 97
  & \textbf{95.33} \\
\bottomrule
\end{tabular}
\end{table*}
\subsection{Experimental Setup}
\label{sec:experimental_setup}

\begin{figure*}[!t]
\centering
\includegraphics[width=0.86\textwidth]{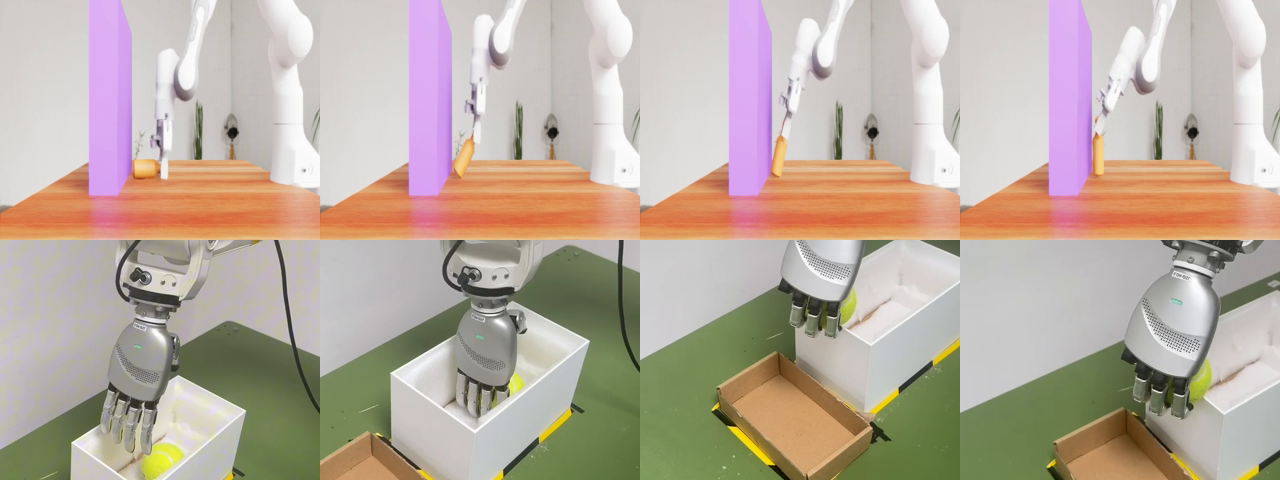}
\caption{Representative manipulation stages in simulation (top) and for the real-world blind-grasp task (bottom). In the real-world view, the camera observes the box exterior while the box contents remain hidden.}
\label{fig:manipulation_sequences}
\end{figure*}

\paragraph{Simulation benchmark.}
We evaluate CAFT on six simulated manipulation tasks from the UniVTAC benchmark~\cite{chen2026univtac}: Lift Bottle, Pull-out Key, Lift Can, Put Bottle, Insert Hole, and Insert Tube. These tasks cover object lifting and placement, key extraction, and insertion. Figure~\ref{fig:manipulation_sequences} shows representative stages from a simulated manipulation rollout and the real-world blind-grasp task.

\paragraph{Real-world setup.}
The physical setup consists of chest- and head-mounted cameras, a Rokae robotic arm, and a LinkerBot O6 hand equipped with fingertip tactile sensors. For blind grasp, the chest-mounted camera is provided to the policy and observes the box exterior but not its contents. For Lift Bottle and Pour Water (see the supplementary material), only the head-mounted camera is provided to the policy, and occlusion plates are attached at the wrist to partially block the camera's view of the hand--object contact region, thereby encouraging the policies to rely more on tactile feedback. Both FTP-1 and CAFT + FTP-1 are retrained from task-specific real-world demonstrations rather than directly deploying simulation checkpoints. For each task, both policies use the same 100 demonstrations and matched update counts, batch sizes, and checkpoint-selection rules.

\paragraph{Tactile data and calibration.}
The interface, saturation, and representation-probing experiments use tactile data collected from physical O6 and G20 sensors. O6 uses the manufacturer calibration, while G20 uses a fingertip-specific mapping fitted from calibration episodes. The same calibrated data are used for heterogeneous CAFT pretraining. In contrast, the six policy tasks are trained and evaluated in the UniVTAC simulator. All six simulation tasks use a two-pad visuotactile gripper, with synchronized tactile images and three-component contact-force arrays. The supplementary material details the sensor configuration and simulation force extraction.


\paragraph{Policies and evaluation protocol.}
We evaluate CAFT with FTP-1~\cite{yuan2026ftp1} and UniVTAC-ACT$^*$ policies. The FTP-1 baseline uses sensor-specific tactile tokenizers on native sensor inputs and a shared tactile expert. CAFT + FTP-1 replaces both the input and the tokenizers with calibrated force inputs and a shared tactile encoder while retaining the remaining FTP-1 components. UniVTAC-ACT$^*$ follows the ACT implementation provided by UniVTAC~\cite{chen2026univtac} and ACT~\cite{zhao2023learning}; CAFT replaces its image-based tactile pathway while retaining the policy backbone and action-prediction modules. Within each policy family, CAFT and the corresponding baseline use the same task-specific training data, number of training updates, and checkpoint-selection rule.

Each task-policy pair is evaluated over 100 episodes with paired evaluation seeds from 100000 to 100099. We report task-level success rates and their unweighted mean across the six tasks. Additional training and implementation details are provided in the supplementary material.
Recent cross-sensor representation methods are not included as additional rows in Table~\ref{tab:sim_success} because no matched comparison is currently available. HTT and TactX use sensor- or modality-specific encoders trained with paired contacts, UniForce learns a force-grounded latent through paired inverse and forward dynamics, and LingBot-Touch uses modality-specific tokenizers. None provides a pretrained O6/G20 calibrated-force branch or a policy checkpoint evaluated on UniVTAC. Adding these methods would therefore confound the tactile representation with different sensor hardware, pretraining data, and policy training. The supplementary material reports their release status and the specific adaptation each would require.
\subsection{Calibration Evaluation}
\label{sec:calibration_evaluation}

We evaluate the calibrated contact-force interface along two dimensions: the agreement between sensor observations and force targets, and the coverage of the resulting measurements relative to the normalization range and each sensor's hardware full-scale limit.

O6 uses the manufacturer-provided per-taxel calibration and is not recalibrated in this work; it provides calibrated normal force up to its known hardware full-scale limit. For G20, we fit a separate ridge-regression model for each fingertip that predicts \([F_x,F_y,|F_z|]\) from the complete normalized \(12\times12\times3\) deformation map. The regularization parameter is selected using episode-level splits within the training set only. Calibration and validation use disjoint episodes.

The G20 mapping yields held-out MAEs of 0.053 N, 0.071 N, and 0.254 N for the \(x\), \(y\), and \(z\) components. A complete breakdown, including the observed validation ranges, is reported in the supplementary material. Because the reference is the G20 SDK \texttt{wrench\_raw} output and the official test split is empty, these results measure internal consistency rather than full-range metrological accuracy.

Hardware saturation is sparse in the evaluated data. In the downstream Put Bottle data, 2,747 of 15,279,600 valid O6 taxel samples saturate, corresponding to 0.018\% of observations and 65 of 116 episodes. No G20 force sample saturates in the pretraining data. Full threshold definitions, percentile statistics, and episode-level counts are reported in the supplementary material.

\subsection{Policy Performance}
\label{sec:policy_performance}

Table~\ref{tab:sim_success} compares task success rates for the reference policies and the controlled CAFT comparisons.
These policy experiments measure the complete CAFT pipeline rather than any individual component.

CAFT + FTP-1 achieves a mean success rate of 95.33\%, exceeding the FTP-1 baseline by 28.67 percentage points. It improves all six tasks and reaches at least 84\% on every task.

With UniVTAC-ACT$^*$, CAFT increases the mean success rate from 47.83\% to 60.00\%. Task-level gains vary, with the largest improvement on Insert Tube and a three-point decrease on Pull-out Key. CAFT therefore improves the average performance of both evaluated policy architectures.

We next evaluate heterogeneous and single-sensor pretraining using a linear probe.

\subsection{Representation Probing}
\label{sec:tactile_pretraining_eval}

We use Put Bottle as a held-out task to probe whether heterogeneous pretraining produces a more useful tactile representation than single-sensor pretraining. The encoder is pretrained on O6 resistive and G20 vision-based tactile data collected during Pour Water, while the Put Bottle task uses O6 tactile observations. We compare three initializations: training from scratch, pretraining on O6 data alone, and pretraining on both O6 and G20 data.

For each initialization, we continue training the encoder for 1,000 steps on Put Bottle observations using the same masked-reconstruction objective. We then freeze the encoder and train a linear probe to classify task phases from its features. To assess the pretrained representations before adaptation, we also evaluate the O6-only and heterogeneous pretrained encoders using the same protocol.

For each encoder, we extract features from the frozen representation by mean-pooling over the temporal and finger dimensions. We standardize the pooled features and train a logistic-regression probe to classify four task phases: approach, grasp, hold, and release. The probe is evaluated on tactile observations from 10 held-out O6 episodes, with up to eight temporal anchors sampled per phase in each episode. We use five-fold GroupKFold cross-validation, grouping samples by episode, and report the four-class balanced accuracy (BA4), computed as the mean recall across the four phases. The phase labels are generated by heuristics based on hand aperture and tactile-force measurements and are then manually verified.

\begin{figure*}[!t]
\centering
\includegraphics[width=0.90\textwidth]{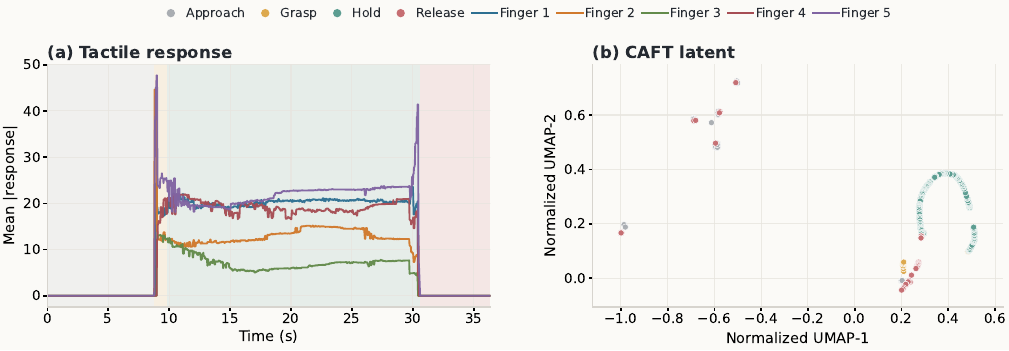}
\caption{\textbf{Pretrained tactile representations.} Left: five-finger tactile responses with phase shading. Right: frozen CAFT features projected by UMAP and colored by phase. Phase labels are used only for coloring.}
\label{fig:latent_probing}
\end{figure*}

\begin{table}[!b]
\centering
  \caption{Linear-probe BA4 (\%) on Put Bottle before and after 1,000 steps of self-supervised training on Put Bottle tactile observations. A dash indicates that the randomly initialized encoder was not evaluated before target-task training.}
  \label{tab:pretraining_probe}
  \small
  \setlength{\tabcolsep}{5pt}
  \begin{tabular}{lcc}
  \toprule
  \textbf{Initialization} & \textbf{Before 1k} & \textbf{After 1k} \\
  \midrule
  Random initialization & -- & 72.40 \\
  O6-only pretraining & 74.66 & 73.09 \\
  O6+G20 pretraining & \textbf{78.72} & \textbf{76.19} \\
  \bottomrule
  \end{tabular}
  \end{table}

\begin{table*}[!t]
\centering
\caption{Ablation of pretraining, force input, and observation history on six simulated UniVTAC tasks. Success rates are reported in percent; \(\Delta\) denotes the mean difference from FTP-1 in percentage points. The force-free variant uses raw visuotactile images and a different encoder, so this comparison measures complete input pipelines.}
  \label{tab:ablation}
  \small
  \setlength{\tabcolsep}{4pt}
  \resizebox{\textwidth}{!}{%
  \begin{tabular}{lllcccccccc}
  \toprule
  \textbf{Input} & \textbf{Tactile encoder path} & \textbf{Method} &
  \textbf{Lift Bottle} & \textbf{Pull-out Key} & \textbf{Lift Can} &
  \textbf{Put Bottle} & \textbf{Insert Hole} & \textbf{Insert Tube} &
  \textbf{Mean} & \(\boldsymbol{\Delta}\) \\
  \midrule
  Sensor-native input & Sensor-specific &
  FTP-1 &
  97 & 48 & 65 & 47 & 64 & 79 & 66.67 & -- \\

  Calibrated force & Shared CAFT (no pretraining) &
  CAFT + FTP-1 (w/o pretraining) &
  96 & 97 & 97 & 78 & 96 & 97 & 93.50 & +26.83 \\

  Calibrated force & Shared CAFT w/o history &
  CAFT + FTP-1 (w/o history) &
  87 & 73 & 96 & 71 & 90 & 97 & 85.67 & +19.00 \\

  Raw visuotactile image & Image-specific sequence encoder &
  CAFT + FTP-1 (w/o force input) &
  56 & 90 & 93 & 79 & 88 & 96 & 83.67 & +17.00 \\

  \midrule
  Calibrated force & Shared CAFT &
  CAFT + FTP-1 &
  98 & 99 & 97 & 84 & 97 & 97 & \textbf{95.33} & \textbf{+28.67} \\
  \bottomrule
  \end{tabular}
  }
  \end{table*}

Table~\ref{tab:pretraining_probe} reports BA4 on Put Bottle. Before task adaptation, heterogeneous pretraining reaches 78.72\%, compared with 74.66\% for O6-only pretraining. After 1,000 adaptation steps, heterogeneous pretraining remains highest at 76.19\%, compared with 73.09\% for O6-only and 72.40\% for random initialization. The post-adaptation score is 2.53 points below the heterogeneous model's pre-adaptation score.

These results provide representation-level evidence, complementary to the policy-level evaluation of the complete CAFT integration.

Figure~\ref{fig:latent_probing} visualizes frozen CAFT features on held-out O6 Pour Water observations after heterogeneous Pour Water pretraining followed by 1,000 steps of Put Bottle adaptation. Hold-phase features exhibit a coherent structure, while approach and release partially overlap; the visualization protocol is provided in the supplementary material.


\subsection{Ablation Study}
\label{sec:ablation}

We ablate heterogeneous pretraining, observation history, and force-input extraction for CAFT + FTP-1. The pretrained variants use the shared O6+G20 masked force-reconstruction encoder from Sec.~\ref{sec:method_pretraining}, trained on combined sensor windows without sensor-specific loss weighting; the variant without pretraining uses the same architecture trained from scratch. Raw visuotactile images use an image-specific encoder and therefore measure the complete input pipeline.

The complete model reaches 95.33\%, exceeding FTP-1 by 28.67 percentage points and outperforming all three ablated variants.

Finally, we evaluate whether the calibrated tactile interface can be deployed on physical hardware.

\subsection{Real-World Evaluation}
\label{sec:real_world_evaluation}

We evaluate FTP-1 and CAFT + FTP-1 on three physical O6 tasks: blind grasp, Pour Water, and Lift Bottle. The supplementary material shows the Lift Bottle and Pour Water setups and provides the task definitions and trial protocol. Each task-policy pair uses 20 trials. Table~\ref{tab:real_world_results} reports success counts and rates.

On blind grasp, both policies succeed in 14 of 20 trials. This serves as a compatibility check: CAFT can be deployed on the physical system without an observed drop from the FTP-1 baseline at this sample size. Pour Water increases from 8/20 (40.0\%) to 10/20 (50.0\%), a gain of 10.0 percentage points, and Lift Bottle increases from 1/20 (5.0\%) to 8/20 (40.0\%), a gain of 35.0 percentage points. The Lift Bottle result has the largest observed improvement.

Because each task contains only 20 trials, these results are descriptive and exploratory. In particular, the identical blind-grasp counts do not establish equivalence, and the task-level differences require larger controlled evaluations. UniVTAC-ACT$^*$ uses a visuotactile setup and is therefore not included in the O6 experiments.

\begin{table}[!htbp]
\centering
\caption{Real-world O6 evaluation across three tasks. Each task-policy pair uses
20 physical trials. Entries are success count and success rate.}
\label{tab:real_world_results}
\small
\setlength{\tabcolsep}{4pt}
\begin{tabular}{lcc}
\toprule
\textbf{Task} & \textbf{FTP-1} & \textbf{CAFT + FTP-1} \\
\midrule
Blind grasp &
14/20 (70.0\%) & 14/20 (70.0\%) \\
Pour Water &
8/20 (40.0\%) & 10/20 (50.0\%) \\
Lift Bottle &
1/20 (5.0\%) & 8/20 (40.0\%) \\
\bottomrule
\end{tabular}
\end{table}

%% file: sec/5_conclusion.tex
\section{Conclusion and Limitations}

We present CAFT, a shared tactile encoder that processes heterogeneous inputs from resistive and vision-based tactile sensors by encoding force signals, contact locations, and temporal context in a common representation. Experiments show that integrating CAFT improves the mean performance of both FTP-1 and UniVTAC-ACT$^*$ across the evaluated simulation tasks, while tactile-pretraining results support the value of heterogeneous sensor data. An exploratory real-world O6 study with 20 trials per task-policy pair further shows no observed regression on blind grasp and higher observed success on Pour Water and Lift Bottle.

Four limitations remain. First, physical validation covers O6 and G20, while policy evaluation uses a simulated two-pad GelSight Mini configuration; although the interface can represent other force-sensitive sensors, Hall-effect sensors are not experimentally evaluated. Second, the real-world evidence comprises three O6 tasks with 20 trials per task-policy pair, so broader task coverage and larger evaluations are needed to characterize representational transfer. Third, we evaluate only ACT-based and FTP-1 backbones, leaving generalization to other policy families unverified. Fourth, the pretraining ablation uses a fixed O6+G20 corpus, leaving scaling to broader pretraining data unverified.

Future work will scale heterogeneous pretraining and evaluate CAFT with additional policy families.


%% file: sec/6_llm_statement.tex
\section*{LLM Usage Statement}

OpenAI ChatGPT/Codex was used to assist with manuscript editing, structural
review, wording, LaTeX formatting and debugging, citation checking, and
supplementary-material organization. The authors independently reviewed and
verified all affected text, citations, and technical claims and take full
responsibility for the submitted manuscript. No LLM or generative AI tool was
used as an author, to generate experimental data, or to produce the reported
experimental results.

%% file: sec/X_suppl.tex
\appendix
\section{Training and Implementation Details}
\label{app:training_details}

\subsection{Simulation Tactile Inputs}
\label{app:simulation_tactile_inputs}

All six simulation tasks use the same two-pad GelSight Mini gripper configuration. O6 and G20 refer to the physical sensors used for tactile pretraining and real-world evaluation, rather than the simulated sensor configuration. Table~\ref{tab:simulation_tactile_inputs} summarizes the simulation inputs.


\begin{table}[!htbp]
\centering
\caption{Tactile configuration shared by all six UniVTAC simulation tasks. Each pad provides both marker-rendered tactile images and three-component force observations.}
\label{tab:simulation_tactile_inputs}
\small
\setlength{\tabcolsep}{4pt}
\begin{tabular}{@{}p{0.37\textwidth}p{0.25\textwidth}cc@{}}
\toprule
\textbf{Tasks} & \textbf{Simulated sensor} & \textbf{Force components} & \textbf{Regions / grid} \\
\midrule
Lift Bottle, Pull-out Key, Lift Can, Put Bottle, Insert Hole, Insert Tube & Two-pad GelSight Mini gripper & $F_x,F_y,F_z$ & $2\times(9\times8)$ \\
\bottomrule
\end{tabular}
\end{table}


We extract nodal contact forces from the simulator and express them in the initial gelpad-local frame. For each pad, fixed bilinear weights distribute the forces of 52 surface nodes onto a $9\times8$ grid while preserving their vector sum. Each grid location therefore stores a three-component force contribution in Newtons, rather than a pressure value. The two pad arrays are stacked to form a $2\times9\times8\times3$ observation. This procedure extracts simulated forces directly; it does not estimate forces from tactile images or apply the physical O6/G20 calibration mappings.

The raw-image pipeline uses the corresponding marker-rendered tactile images from the left and right pads. Image and force views are exported from the same recorded episodes with matching frame indices, robot states, and action targets. This pairing ensures that both input pipelines have observations for the same task trajectories.


\subsection{Downstream Policy Training and Evaluation}
\label{sec:downstream_training_details}

We evaluate CAFT with two policy families: FTP-1 and UniVTAC-ACT$^*$. For each policy family and task, the CAFT model and its corresponding baseline use the
same task-specific training data, number of training updates, and checkpoint-selection rule. The CAFT encoder is initialized from heterogeneous tactile
pretraining. In FTP-1, it replaces the sensor-specific tactile tokenizers while the remaining policy components are retained. In UniVTAC-ACT$^*$, it replaces
the image-based tactile pathway while the ACT policy backbone and action-prediction modules are retained.

At the start of downstream training, the CAFT encoder is jointly optimized with the policy during a short warm-up phase. The encoder is then frozen while the
remaining trainable policy parameters continue to be optimized. FTP-1 and UniVTAC-ACT$^*$ use their respective task-specific training configurations.
Table~\ref{tab:downstream_training_protocol} summarizes the controlled training and evaluation protocol.

\begin{table}[!htbp]
\centering
\caption{Downstream policy training and evaluation protocol for the controlled comparisons.}
\label{tab:downstream_training_protocol}
\small
\setlength{\tabcolsep}{4pt}
\renewcommand{\arraystretch}{1.08}
\begin{tabular}{@{}p{0.22\textwidth}p{0.73\textwidth}@{}}
\toprule
\textbf{Item} & \textbf{Protocol} \\
\midrule
Training data & For each task, the baseline and its corresponding CAFT model use the same task-specific training data. \\
Training budget & The baseline and CAFT model in each comparison use the same number of training updates. \\
Checkpoint selection & The same checkpoint-selection rule is used for both models in each comparison. \\
CAFT initialization & The CAFT encoder is initialized from heterogeneous tactile pretraining. \\
FTP-1 integration & CAFT replaces the sensor-specific tactile tokenizers and uses calibrated force inputs; the remaining policy components are retained. \\
UniVTAC-ACT$^*$ integration & CAFT replaces the image-based tactile pathway; the ACT backbone and action-prediction modules are retained. \\
Encoder training & The CAFT encoder is jointly optimized with the policy during a short warm-up phase and then frozen. \\
\bottomrule
\end{tabular}
\end{table}

We evaluate each task-policy pair over 100 episodes. Within each baseline-CAFT comparison, both models use the same evaluation seeds, from 100000 to 100099.
The success rate for each task is the number of successful episodes divided by 100. The mean success rate across the six tasks is the unweighted arithmetic
mean of the task-level success rates.

\section{Additional Evaluation Details}
\label{sec:appendix_statistics}

\subsection{G20 Calibration Details}
\label{sec:appendix_calibration}

Each fingertip uses a separately fitted ridge-regression model that predicts
\([F_x,F_y,|F_z|]\) from the normalized \(12\times12\times3\) deformation map.
The regularization parameter is selected within the training episodes, and
calibration and validation use disjoint episodes.
The nominal-range column in Table~\ref{tab:g20_calibration} reports G20 SDK
metadata used only to contextualize validation coverage; it does not define the
shared normalization scale \(F_{\mathrm{ref}}\) used by CAFT.

\begin{table}[!htbp]
\centering
\caption{Agreement between G20 deformation-predicted forces and the G20 SDK
\texttt{wrench\_raw} target on held-out validation episodes. Errors and ranges
are reported in Newtons. The reference target is the SDK force output rather
than an independent force sensor; the results measure internal consistency, not
absolute metrological accuracy.}
\label{tab:g20_calibration}
\small
\setlength{\tabcolsep}{4pt}
\resizebox{\textwidth}{!}{%
\begin{tabular}{lccccccccc}
\toprule
\textbf{Sensor/component} & \textbf{Nominal SDK range} &
\textbf{Observed validation range} & \textbf{Episodes (cal./val.)} &
\textbf{Finger frames (cal./val.)} & \textbf{Bias} &
\textbf{MAE} & \textbf{RMSE} & \textbf{Max AE} & \(\boldsymbol{R^2}\) \\
\midrule
G20 (\(x\)) & \([-30,30]\) N & \([-2.432,2.180]\) N & 164/14 &
559,090/44,823 & +0.018 N & 0.053 N & 0.110 N & 1.920 N & 0.798 \\
G20 (\(y\)) & \([-30,30]\) N & \([-8.282,0.666]\) N & 164/14 &
559,090/44,823 & +0.004 N & 0.071 N & 0.150 N & 2.633 N & 0.867 \\
G20 (\(z\)) & \([0,30]\) N & \([0,11.174]\) N & 164/14 &
559,090/44,823 & +0.041 N & 0.254 N & 0.467 N & 5.969 N & 0.840 \\
\bottomrule
\end{tabular}
}
\end{table}

The official G20 test split is empty, so the validation split serves as the
test-equivalent held-out set. The reported finger-frame counts are not
independent samples because frames from the same episode are temporally
correlated; the effective held-out sample size is 14 episodes. The nominal SDK
ranges listed in the table are substantially wider than the observed validation
ranges. We therefore make no claim of full-range accuracy. Independent
metrological validation would require a separate test set and an external
force/torque reference.

\subsection{Hardware Saturation Statistics}
\label{sec:appendix_saturation}

CAFT normalizes calibrated forces using the shared physical reference \(F_{\mathrm{ref}}\), while hardware saturation is identified by the sensor-specific limits \(F_{r,c}^{\mathrm{sat}}\). \(F_{\mathrm{ref}}\) is a fixed normalization constant selected before training, whereas \(F_{r,c}^{\mathrm{sat}}\) is provided by the sensor calibration and hardware specification. The saturation statistics include all valid frames from accepted episodes and exclude mask-invalid observations and QC-filtered spikes. O6 counts valid taxel samples, whereas G20 counts valid fingertip-force samples.
The concrete values of \(F_{\mathrm{ref}}\) and \(F_{r,c}^{\mathrm{sat}}\) are stored in the released experiment configuration.

\begin{table}[!htbp]
\centering
\caption{Hardware full-scale saturation in the pretraining and downstream force
data. Saturation uses the known sensor-specific threshold
\(F_{r,c}^{\mathrm{sat}}\). This threshold is distinct from the shared
normalization scale \(F_{\mathrm{ref}}\). p99 is computed before clipping. O6
counts valid taxel samples; G20 counts valid fingertip-force samples. Counts are
abbreviated with M and k for readability.}
\label{tab:force_saturation}
\footnotesize
\setlength{\tabcolsep}{2.5pt}
\begin{tabular*}{\columnwidth}{@{\extracolsep{\fill}}lrrrr@{}}
\toprule
\textbf{Sensor/component} & \textbf{Valid obs.} & \textbf{p99} &
\shortstack{\textbf{Sat.}\\\textbf{obs.}} &
\shortstack{\textbf{Sat.}\\\textbf{ep.}} \\
\midrule
\multicolumn{5}{@{}l}{\textit{Pour Water pretraining}} \\
O6 (\(z\))  & 34.0M  & 11.3 N & 10 (\(<\)0.001\%) & 1/142 \\
G20 (\(x\)) & 393k   & 1.3 N  & 0                  & 0 \\
G20 (\(y\)) & 393k   & 1.6 N  & 0                  & 0 \\
G20 (\(z\)) & 393k   & 5.6 N  & 0                  & 0 \\
\midrule
\multicolumn{5}{@{}l}{\textit{Downstream Put Bottle policy data}} \\
O6 (\(z\))  & 15.28M & 12.2 N & 2,747 (0.018\%) & 65/116 \\
\bottomrule
\end{tabular*}
\end{table}

Full-scale saturation is rare in the evaluated data. During Pour Water
pretraining, only 10 of 34,030,160 valid O6 taxel samples reach the hardware
full-scale threshold, affecting 1 of 142 episodes, and no G20 force sample
saturates. In the downstream Put Bottle data, 2,747 of 15,279,600 valid O6
samples saturate. Although 56.0\% of episodes contain at least one saturated
sample, the 99th-percentile force remains 12.157 N, below the O6 hardware limit
\(F_{\mathrm{O6},z}^{\mathrm{sat}}\). Saturation therefore occupies a small fraction of the measured data and
is confined to the extreme force tail rather than the typical operating range.

\subsection{Comparability of Recent Cross-Sensor Methods}
\label{sec:appendix_recent_baselines}

We integrate O6-adapted HTT~\cite{bi2026htt} and LingBot-Touch~\cite{han2026lingbot} encoders into FTP-1 and compare them with the original FTP-1 tactile encoder and CAFT on Pour Water. Training settings and results are provided in Sec.~\ref{app:real_world_encoder_transfer}. Table~\ref{tab:recent_release_status} summarizes the public releases and sensor adaptation requirements of related methods.

\begin{table}[!htbp]
  \centering
  \caption{Release status of recent cross-sensor tactile representation methods
  as of 17 November 2026. ``Paper'' and ``public release'' give the first arXiv
  posting and the first public code/data/checkpoint release dates. The final column also identifies the O6 adaptations used in our supplementary comparison.}
  \label{tab:recent_release_status}
  \footnotesize
  \setlength{\tabcolsep}{4pt}
  \begin{tabular}{@{}p{0.12\textwidth}p{0.10\textwidth}p{0.23\textwidth}
      p{0.43\textwidth}@{}}
  \toprule
  \textbf{Method} & \textbf{Paper / release} & \textbf{Target sensors} &
  \textbf{Public release and sensor adaptation} \\
  \midrule
  HTT~\cite{bi2026htt} &
  \href{https://arxiv.org/abs/2606.29948}{29 Jun} /
  \href{https://github.com/jxbi1010/HTT}{23 Jul} &
  GelSight Mini, 9DTact, Xela uSkin, Tac-02 &
  Code, paired HPT data, and a checkpoint are public. The released model has
  sensor-specific encoders. We adapt its input interface to O6 for the Pour Water comparison. \\
  TactX~\cite{park2026tactx} &
  \href{https://arxiv.org/abs/2606.31236}{30 Jun} /
  \href{https://github.com/tactx-project/TactX}{21 Oct} &
  Daimon, eFlesh, FlexiTac &
  Code is public, but paired data and paper checkpoints are not bundled.
  O6/G20 require new modality-specific encoders and paired-contact pretraining. \\
  UniForce~\cite{chen2026uniforce} &
  \href{https://arxiv.org/abs/2602.01153}{1 Feb} / not found &
  GelSight, TacTip, uSkin &
  The paper states that code and data will be released, but no public release
  was found at the check date. Paired force-dynamics data and checkpoints are
  unavailable for O6/G20. \\
  LingBot-Touch~\cite{han2026lingbot} &
  \href{https://arxiv.org/abs/2611.12806}{9 Nov} /
  \href{https://github.com/Robbyant/lingbot-touch}{9 Nov} &
  Piezoresistive, magnetic, and visuotactile families &
  Inference code and released pretrained weights are public. The release uses
  modality-specific tokenizers and fixed sensor geometry. We adapt it to O6 using estimated taxel positions for the Pour Water comparison. \\
  \bottomrule
  \end{tabular}
\end{table}

\section{Real-World Task Setups}
\label{app:real_world_tasks}

\begin{figure}[!htbp]
\centering
\begin{minipage}[t]{0.48\linewidth}
\centering
\includegraphics[width=\linewidth]{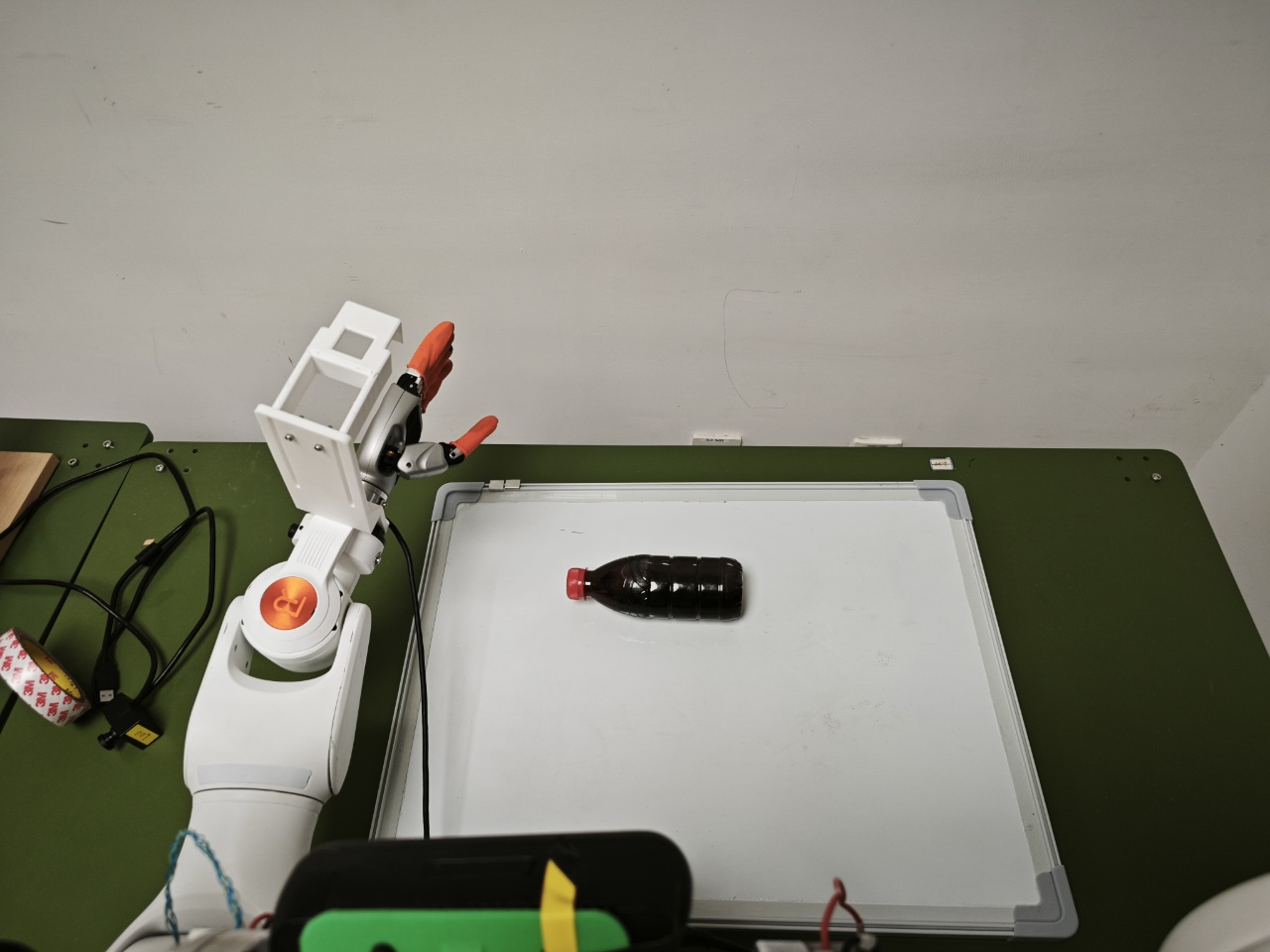}

(a) Lift Bottle
\end{minipage}\hfill
\begin{minipage}[t]{0.48\linewidth}
\centering
\includegraphics[width=\linewidth]{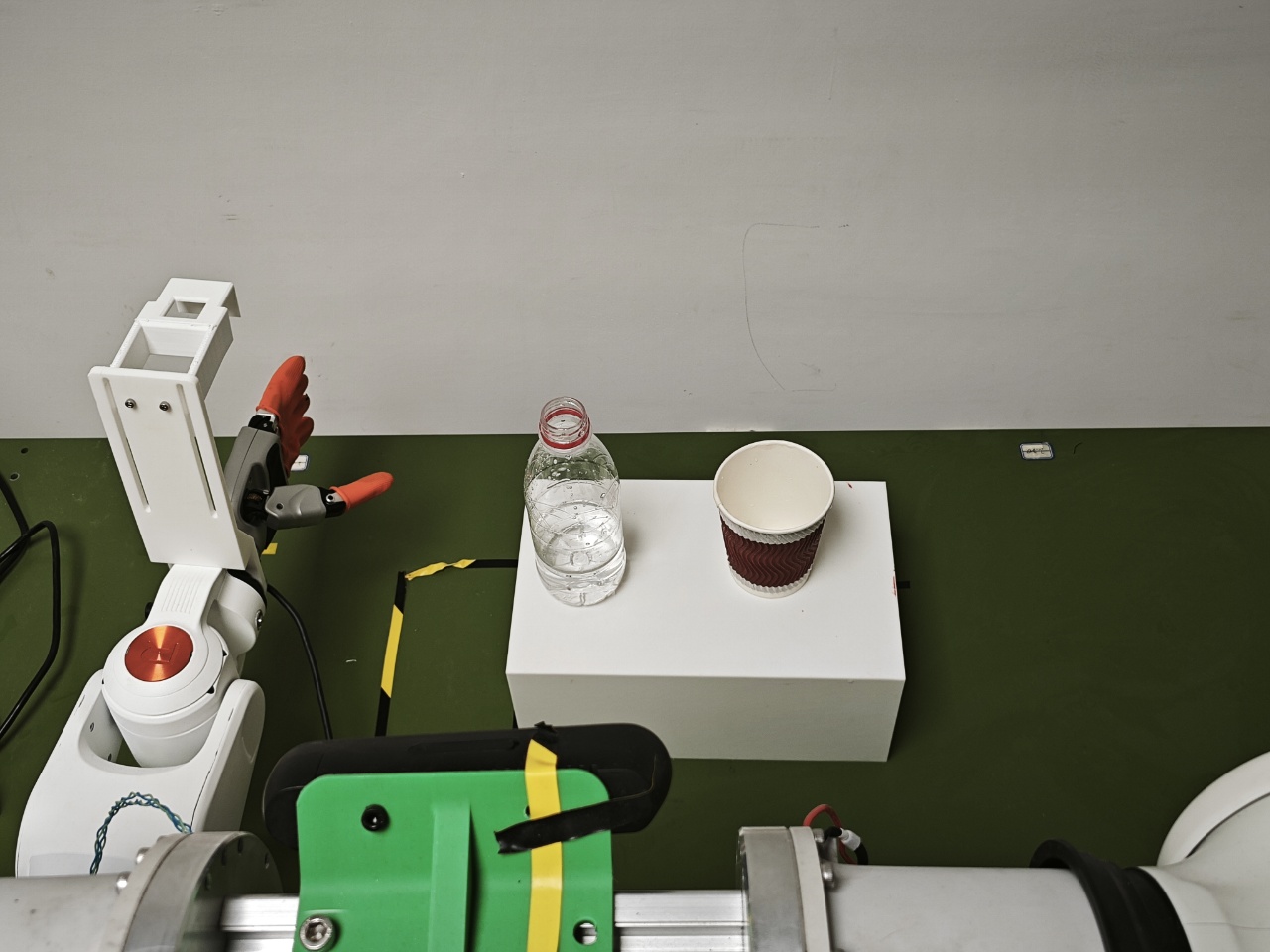}

(b) Pour Water
\end{minipage}
\caption{Real-world O6 task setups. Both tasks retain only the head-mounted camera and use wrist-mounted occlusion plates to reduce visual access to the hand--object contact region. The same Rokae arm, LinkerBot O6 hand, and occlusion setup are used for FTP-1 and CAFT + FTP-1.}
\label{fig:real_world_tasks}
\end{figure}

\subsection{Task Definitions and Trial Protocol}
\label{app:real_world_protocol}

Table~\ref{tab:real_world_success_definitions} defines the success criterion
for each real-world task. Both policies receive the camera observations
described above in addition to O6 tactile and proprioceptive observations.
Instead of directly deploying simulation checkpoints, FTP-1 and CAFT + FTP-1
are retrained using real-world task demonstrations.
For the real-world experiments reported in the main paper, the same 100 demonstrations per task are used to train both
policies.
The two models use matched update counts, batch sizes, and
checkpoint-selection rules.

\begin{table}[!htbp]
\centering
\caption{Real-world task inputs and success criteria. A trial is successful
only when the stated final criterion is satisfied; partial completion is not
counted as success.}
\label{tab:real_world_success_definitions}
\small
\setlength{\tabcolsep}{4pt}
\begin{tabular}{@{}p{0.17\linewidth}p{0.25\linewidth}p{0.50\linewidth}@{}}
\toprule
\textbf{Task} & \textbf{Camera input} & \textbf{Success criterion} \\
\midrule
Blind grasp & Chest-mounted; box visible, contents hidden &
The robot picks up the tennis ball from the box and places it into the cardboard target box. \\
Pour Water & Head-mounted; wrist occluders &
The robot lifts the bottle and pours all of its water into the cup without spillage. \\
Lift Bottle & Head-mounted; wrist occluders &
The bottle is finally placed upright. \\
\bottomrule
\end{tabular}
\end{table}

For each task-policy pair, we conduct 20 trials. Object and bottle initial
poses are randomized within a fixed workspace region and are not constrained to
reproduce demonstration configurations. The two policies are evaluated under
matched initial conditions.

\subsection{Tactile Encoder Transfer on Pour Water}
\label{app:real_world_encoder_transfer}

In an additional experiment with an expanded demonstration dataset, we compare four tactile encoder configurations on the real-world Pour Water task using the O6 piezoresistive tactile sensor. All policies are trained on the same O6 dataset, which contains 222 training episodes and 18 validation episodes. The policy is initialized from the same FTP-1 checkpoint and trained for 30,000 updates with a global batch size of 64. For each configuration, we evaluate the checkpoint at update 30,000.

To preserve each encoder's intended input interface, we use its native temporal input structure rather than impose a shared history length. The original FTP-1 tactile pathway~\cite{yuan2026ftp1} uses the current observation; CAFT uses a 9-frame history, LingBot-Touch~\cite{han2026lingbot} uses a 16-frame window, and HTT~\cite{bi2026htt} uses a 20-frame window. History-based inputs are sampled at 30~Hz. CAFT, LingBot-Touch, and HTT are initialized from their respective pretrained tactile checkpoints. CAFT follows the policy-training protocol described in the main paper. HTT is frozen for the first 500 updates and then fine-tuned with a learning-rate multiplier of 0.1; the pretrained LingBot-Touch encoder remains frozen during policy training. For LingBot-Touch, O6 taxel positions are mapped using estimated sensor geometry.

We evaluate each configuration in 20 real-robot trials using the Pour Water success criterion in Table~\ref{tab:real_world_success_definitions}. Table~\ref{tab:realworld_encoder_transfer} reports the number of successful trials and the corresponding success rate.

\begin{table}[!htbp]
\centering
\caption{Real-robot success rates on Pour Water using O6 tactile observations. All configurations use the FTP-1 policy backbone.}
\label{tab:realworld_encoder_transfer}
\small
\setlength{\tabcolsep}{6pt}
\begin{tabular}{@{}lcc@{}}
\toprule
\textbf{Model} & \textbf{Successes / Trials} & \textbf{Success rate (\%)} \\
\midrule
FTP-1~\cite{yuan2026ftp1} & 12 / 20 & 60 \\
CAFT + FTP-1 & 15 / 20 & 75 \\
LingBot-Touch + FTP-1~\cite{han2026lingbot} & 14 / 20 & 70 \\
HTT + FTP-1~\cite{bi2026htt} & 12 / 20 & 60 \\
\bottomrule
\end{tabular}
\end{table}

CAFT obtains the highest success rate in this 20-trial evaluation, exceeding the original FTP-1 configuration by 15 percentage points. Since each method uses its native temporal input structure and pretrained tactile initialization, these results compare complete encoder-policy configurations; they do not isolate the effect of tactile representation from differences in temporal context or pretraining.


\section{Tactile Representation Visualization}
\label{app:latent_visualization}

We freeze the CAFT encoder after heterogeneous O6 and G20 Pour Water pretraining followed by 1,000 steps of Put Bottle adaptation, and extract features from 4,303 observation windows across ten held-out O6 Pour Water episodes. For each window, we average each finger's history-aware features over time and concatenate the five finger vectors. This differs from the linear probe in the Representation Probing section of the main paper, which averages over both time and fingers.

We fit a two-dimensional UMAP projection jointly to all window features using cosine distance, 50 neighbors, a minimum distance of 0.05, and random seed 42. Phase labels are not used during fitting; they are assigned using the heuristic protocol described in the Representation Probing section of the main paper and used only to color the points. Each projected coordinate is independently min--max normalized to $[-1,1]$ over all 4,303 windows. The main-paper visualization displays all 431 sampled windows from one episode. The left panel shows each finger's mean absolute tactile response over its sensing grid, with the same phase colors used for background shading. The projection provides a qualitative view of phase-related structure; it does not by itself establish an advantage over random initialization.
